\documentclass{article}

\usepackage[preprint]{neurips_2026}
\usepackage[T1]{fontenc}
\usepackage{amsmath}
\usepackage{booktabs}
\usepackage{graphicx}
\usepackage{float}
\usepackage{needspace}
\usepackage{tikz}
\usetikzlibrary{arrows.meta,positioning}
\usepackage[pdfusetitle]{hyperref}
\usepackage{url}

\definecolor{transferblue}{HTML}{135B83}
\definecolor{controlgray}{HTML}{485565}
\definecolor{controlamber}{HTML}{A34A12}
\newcommand{\paperequalcontribution}{Both authors contributed equally.}
\newcommand{\paperpdfauthor}{Maxwell Fung, Arman Omidvar}
\newcommand{\paperauthors}{%
  Maxwell Fung\thanks{\paperequalcontribution}\\
  UC Berkeley College of Computing,\\
  Data Science, and Society\\
  \href{mailto:maxwellfung@berkeley.edu}{\texttt{maxwellfung@berkeley.edu}}
  \And
  Arman Omidvar\footnotemark[1]\\
  UC Berkeley College of Computing,\\
  Data Science, and Society\\
  \href{mailto:cyclanthaceae@berkeley.edu}{\texttt{cyclanthaceae@berkeley.edu}}
}
\hypersetup{hidelinks,breaklinks=true,pdfauthor={\paperpdfauthor}}
\title{Stress-Testing Plato's Key Across Training Corpora}
\author{\paperauthors}
\newcommand{\HistoricalDirectionRows}{%
  GPT-Neo (EN) & Phi-2 (EN) & \(19\to14\) & 55.3 & 5.3 & 65.2 & 30.7 \\
  Phi-2 (EN) & GPT-Neo (EN) & \(10\to10\) & 55.4 & 4.3 & 57.3 & 39.9 \\
  Phi-2 (EN) & Polyglot-Ko (KO) & \(10\to10\) & 48.7 & 2.3 & 47.5 & 32.0 \\
  Polyglot-Ko (KO) & Phi-2 (EN) & \(19\to10\) & 40.8 & 4.3 & 68.9 & 20.7 \\
}
\newcommand{\HistoricalCheckpointRows}{%
  \texttt{EleutherAI/gpt-neo-2.7B} & \texttt{e24fa291132763e59f4a5422741b424fb5d59056} \\
  \texttt{microsoft/phi-2} & \texttt{810d367871c1d460086d9f82db8696f2e0a0fcd0} \\
  \texttt{EleutherAI/polyglot-ko-3.8b} & \texttt{3c696a71c16b4a4622b7cabf6c5da4ba5a73b548} \\
}
\newcommand{\HistoricalSensitivityRows}{%
  All swaps & 1,200 & 15 & \(-10.7\) \([-12.7,\,-8.7]\) & \(-8.9\) \([-12.7,\,-5.4]\) \\
  Language facts & 706 & 5 & \(-17.9\) \([-20.6,\,-15.2]\) & \(-13.8\) \([-21.0,\,-7.2]\) \\
  Other facts & 494 & 10 & \(-0.3\) \([-3.2,\,2.8]\) & \(-6.5\) \([-10.5,\,-2.4]\) \\
  Without top five donor answers & 745 & 15 & \(-7.8\) \([-10.3,\,-5.4]\) & \(-8.3\) \([-12.2,\,-4.4]\) \\
  Relations with 20+ swaps & 1,156 & 9 & \(-10.9\) \([-12.9,\,-8.8]\) & \(-10.6\) \([-13.1,\,-8.1]\) \\
  Other relations with 20+ swaps & 458 & 5 & \(-0.1\) \([-3.3,\,3.1]\) & \(-6.5\) \([-9.8,\,-3.2]\) \\
}
\newcommand{\HistoricalRelationRows}{%
  P103* & Native language & 281 & 86.1 & 69.0 & 74.0 \\
  P37* & Official language & 281 & 66.2 & 43.1 & 39.5 \\
  P27 & Country of citizenship & 281 & 31.5 & 50.9 & 24.6 \\
  P495 & Country of origin & 93 & 44.6 & 51.6 & 23.7 \\
  P364* & Original language & 79 & 64.6 & 41.8 & 72.2 \\
  P1412* & Languages spoken, written or signed & 57 & 41.2 & 35.1 & 15.8 \\
  P36 & Capital & 38 & 30.3 & 5.3 & 2.6 \\
  P20 & Place of death & 26 & 48.1 & 42.3 & 38.5 \\
  P17 & Country & 20 & 10.0 & 25.0 & 0.0 \\
  P176 & Manufacturer & 19 & 0.0 & 0.0 & 0.0 \\
  P19 & Place of birth & 13 & 19.2 & 15.4 & 7.7 \\
  P407* & Language of work or name & 8 & 37.5 & 50.0 & 12.5 \\
  P140 & Religion & 2 & 0.0 & 50.0 & 0.0 \\
  P47 & Shares border with & 1 & 0.0 & 0.0 & 0.0 \\
  P127 & Owned by & 1 & 50.0 & 0.0 & 0.0 \\
}
\newcommand{\MacroGap}{-8.9}
\newcommand{\MacroGapLow}{-12.7}
\newcommand{\MacroGapHigh}{-5.4}
\newcommand{\MacroOtherGap}{-6.5}
\newcommand{\MacroOtherGapLow}{-10.5}
\newcommand{\MacroOtherGapHigh}{-2.4}
\newcommand{\MacroShuffleGain}{24.4}
\newcommand{\MacroShuffleGainLow}{21.0}
\newcommand{\MacroShuffleGainHigh}{27.6}

\newcommand{\AllPooled}{-10.7}
\newcommand{\AllPooledLow}{-12.7}
\newcommand{\AllPooledHigh}{-8.7}

\newcommand{\OtherPooled}{-0.3}
\newcommand{\OtherPooledLow}{-3.2}
\newcommand{\OtherPooledHigh}{2.8}
\newcommand{\FixedKoreanDifference}{-13.4}
\newcommand{\FixedKoreanDifferenceLow}{-17.4}
\newcommand{\FixedKoreanDifferenceHigh}{-9.1}

\newcommand{\ReplicationGridRows}{%
  Kanana\(\to\)Apertus & 19.4 & 24.4 & 9.8 & 21.1 & \(3.2\) \([0.02,\,6.2]\) \\
  Apertus\(\to\)Kanana & 30.3 & 6.4 & 36.8 & 20.5 & \(3.8\) \([0.5,\,7.2]\) \\
}
\newcommand{\ReplicationControlRows}{%
  Kanana\(\to\)Apertus & 17.1 & 17.3 & 16.9 & 2.8 & 0.5 \\
  Apertus\(\to\)Kanana & 21.6 & 21.9 & 21.4 & 2.7 & 0.9 \\
}
\newcommand{\ReplicationMapRows}{%
  Kanana\(\to\)Apertus & \(3.2\) \([0.02,\,6.2]\) & \(2.9\) \([0.7,\,5.0]\) & \(-6.5\) \([-9.3,\,-3.9]\) & \(4.1\) \([1.4,\,7.0]\) \\
  Apertus\(\to\)Kanana & \(3.8\) \([0.5,\,7.2]\) & \(3.2\) \([0.6,\,5.9]\) & \(1.0\) \([-1.8,\,3.7]\) & \(2.6\) \([0.05,\,5.1]\) \\
}

\newcommand{\BreadthRows}{%
  EN--ES & 241 & 4 & Qwen3\(\to\)EuroLLM & 23.3 & 38.5 \\
  EN--ES & 241 & 4 & EuroLLM\(\to\)Qwen3 & 15.4 & 15.7 \\
  EN--JA & 222 & 2 & Qwen3\(\to\)EuroLLM & 43.1 & 68.8 \\
  EN--JA & 222 & 2 & EuroLLM\(\to\)Qwen3 & 36.9 & 57.2 \\
  JA--KO & 73 & 1 & Qwen3\(\to\)EuroLLM & 69.9 & 54.8 \\
  JA--KO & 73 & 1 & EuroLLM\(\to\)Qwen3 & 38.4 & 34.2 \\
}

\newcommand{\SplitRows}{%
  27 & 409 & 6 & \(3.2\) \([0.02,\,6.2]\) & \(3.8\) \([0.5,\,7.2]\) \\
  28 & 415 & 6 & \(-3.4\) \([-6.6,\,-0.2]\) & \(-0.7\) \([-3.4,\,1.9]\) \\
  29 & 408 & 6 & \(-3.2\) \([-5.9,\,-0.5]\) & \(1.7\) \([-1.0,\,4.5]\) \\
  Answer-disjoint & 297 & 4 & \(-5.5\) \([-8.0,\,-3.1]\) & \(-14.4\) \([-17.4,\,-11.6]\) \\
}

\newcommand{\DirectNeoRows}{%
  GPT-Neo (EN) & Polyglot-Ko (KO) & \(19\to14\) & 53.2 & 4.2 & 49.2 & 36.8 \\
  Polyglot-Ko (KO) & GPT-Neo (EN) & \(19\to10\) & 43.2 & 5.4 & 57.3 & 25.2 \\
}
\newcommand{\AnswerHoldoutRows}{%
  French & 87 & 69 & \(-28.4\) & \(-23.8\) & \(-22.2\) & \(-26.8\) \\
  German & 35 & 32 & \(-29.5\) & \(-9.5\) & \(-39.0\) & \(-10.5\) \\
  Russian & 35 & 29 & \(-22.9\) & \(-31.4\) & \(-12.4\) & \(-59.0\) \\
  Spanish & 30 & 29 & \(-32.2\) & \(-10.0\) & \(-6.7\) & \(-15.6\) \\
  Italian & 27 & 22 & \(-3.7\) & \(-16.0\) & \(-24.7\) & \(-9.9\) \\
  Japanese & 23 & 15 & \(-13.0\) & \(-4.3\) & \(-4.3\) & \(0.0\) \\
  All six classes & 237 & n/a & \(-23.9\) & \(-18.3\) & \(-19.8\) & \(-23.2\) \\
}
\newcommand{\AnswerShuffleRows}{%
  GPT-Neo\(\to\)Polyglot-Ko & 47.4 & 41.3 & 2.1 & \(6.1\) \([1.4,\,11.0]\) \\
  Polyglot-Ko\(\to\)GPT-Neo & 34.1 & 27.4 & 3.4 & \(6.7\) \([3.1,\,10.2]\) \\
  Phi-2\(\to\)Polyglot-Ko & 67.0 & 70.2 & 2.4 & \(-3.2\) \([-8.0,\,1.5]\) \\
  Polyglot-Ko\(\to\)Phi-2 & 43.7 & 41.8 & 13.8 & \(1.9\) \([-1.6,\,5.8]\) \\
}
\newcommand{\AllPairMacroGap}{\(-6.6\) \([-9.5,\,-3.8]\)}
\newcommand{\AllPairPooledGap}{\(-8.9\) \([-10.9,\,-7.0]\)}
\newcommand{\MeanHoldoutGap}{\(-21.3\) \([-24.3,\,-18.5]\)}
\newcommand{\MeanWithinAnswerGap}{\(2.9\) \([0.6,\,5.2]\)}
\newcommand{\MeanWithinGlobalGap}{\(39.7\) \([36.6,\,42.8]\)}
\newcommand{\AnswerControlSeconds}{121}

\begin{document}
\maketitle

\begin{abstract}
\frenchspacing
The Plato's Key finding supports the Platonic Representation Hypothesis by showing that factual representations can be transferred between language models with a single affine transformation, indicating that different language models converge on similar structures to represent concepts. A counterhypothesis is that this
apparent convergence is primarily an artifact of overlapping or structurally similar pretraining data used on architecturally similar models. We test this by transferring embeddings between monolingual models primarily trained on completely different languages. We compare four LLMs models in total, three English (HPLT English, GPT-Neo and Phi-2) and HPLT Korean. On 1,200 subject-disjoint factual swaps, transfer between HPLT English to HPLT Korean reaches 37.9\% and 34.6\% in the reverse direction, outperforming the respective random chance baseline of 4.7\% and 2.9\%. This shows that LLMs can learn similar, transferable factual representations even when training sources completely differ in content and structure. However, transfer between two English-trained models still achieved higher accuracy than cross-language transfer. Relative to English-to-English transfer between HPLT English and Phi-2, transfer accuracy was 16.0 percentage points lower when HPLT Korean was paired with HPLT English and 17.8 percentage points lower when it was paired with Phi-2.  A linear centered kernel alignment (CKA) analysis also showed that the English models' internal representations are more similar to one another than to HPLT Korean’s. The high representational similarity between the English models, and consistent gaps with the HPLT Korean model could point to higher training data overlap between the English models, or a consistent structural gap between English and Korean.
\end{abstract}

\section{Introduction}
\label{sec:intro}

\citet{cheng2026} show that one language model can use another model's factual subject states after a simple alignment. In a capital-city prompt, for example, inserting a donor model's aligned state for Germany in place of the target model's state for France can switch the answer of the target model from Paris to Berlin. We test the counterhypothesis that this compatibility mainly reflects representational similarity of concepts as a result of training on syntactically or structurally similar datasets. Because English and Korean differ in script and grammatical structure, we attempt state swaps between models trained nearly exclusively on English and Korean datasets, thus removing dataset confounding. Our experiment tests whether factual alignment holds across completely different languages and pretraining data.

To verify disjointness of corpora, we require access to the original pretraining data. The full corpora are not publicly available to audit for most of the open-weight models evaluated in Plato’s Key, as well as for other Korean model candidates such as Polyglot-Ko \citep{ko2023,eleutherpolyglotcard}. We therefore chose HPLT English and HPLT Korean, whose publicly available training corpora allow us to audit text overlap and language distribution directly. Access to the original pretraining data for the other models would let us extend the audit, and investigate how much pretraining data overlap can boost overall transfer accuracy.

Our first experiment transferred subjects between the English and Korean monolingual language models from the HPLT 2.0 Cleaned reference checkpoints. HPLT publishes the language-specific source corpora. We audit passage overlap and language composition of the English and Korean pretraining data sets \citep{burchell2025,hpltrelease2025}. We pair Phi-2 with each HPLT checkpoint on the same set of swaps to establish an English-to-English baseline. We additionally used GPT-Neo-2.7B to test whether the three English checkpoints form a group with similar transfer rates and internal representations. We also evaluate whether accuracy decreases are consistent between the three English models and HPLT Korean.

\paragraph{Related work.}
The Platonic Representation Hypothesis predicts increasing representational similarity between capable models \citep{huh2024}. Geometric comparisons, stitching, and activation swaps test different forms of compatibility \citep{kornblith2019,bansal2021,meng2022,geiger2024}. Cross-language studies show that representations can carry across languages \citep{pires2019,conneau2020,artetxe2020,chang2022}. \citet{zhou2026} fit an alignment on parallel text for a country-capital task. We fit directly on factual subject states and test transfer accuracies across audited pretraining sources. We evaluate recall in both languages because factual probes are sensitive to wording and language \citep{petroni2019,kassner2021,elazar2021,fierro2022,fierro2025,wang2025}.

\section{Experimental design}
\label{sec:design}

\subsection{Model selection and corpus audit}
\label{sec:audit}

\paragraph{Model selection.}
We use HPLT’s final English and Korean reference checkpoints. Both use the Gemma 3 tokenizer, a 24-block Llama-style architecture with 2.15B parameters, and a 100B-token training budget \citep{hpltrelease2025,hpltenglishcard,hpltkoreancard}. We audit every record in the two documented HPLT 2.0 Cleaned source splits, \texttt{eng\_Latn} and \texttt{kor\_Hang} \citep{burchell2025,hpltcleanedcard}. We prompt Phi-2 in English \citep{microsoftphi2card}.

\paragraph{Passage overlap.}
We investigated overlap using the 40,367 English and 464 Korean Parquet files from the pinned release and verified the downloads against their published SHA-256 checksums. Next, we normalized each document to Unicode NFC and collapsed all whitespace. Then we search for exact matches of 100 consecutive Unicode code points at any offset within a document. We chose to merge matching intervals within the Korean records so that each covered character is counted once. The resulting coverage is the proportion of Korean-split characters found in the English split. Appendix~\ref{app:hplt} gives the release pin and matching algorithm.

\paragraph{Language composition.}
We count text characters by language using HPLT’s automatic segment-level language labels. Any missing or misaligned labels count as unclassified. We then intersect the verified match intervals with those segments to measure overlap within the Korean split’s English-labeled segments.

\subsection{Fact panel}
We create an expanded pool by combining English and Korean mLAMA records by Wikidata subject, relation, and answer IDs with bilingual Wikidata property records and labels \citep{kassner2021,vrandecic2014}. Under exact canonical-answer scoring, all three checkpoints recall 7,590 of 114,503 candidate facts in their assigned language. We split the facts by subject ID into 717 map-fitting facts, 83 layer-selection swaps, and 1,200 held-out test swaps across 16 relations, so that in one partition, no subject appears more than once. Each swap pairs two subjects with different answers to the same relation. We use the same partitions and test swaps in all six directions, and ensure each test subject appears once.

\Needspace{11\baselineskip}
\subsection{Alignment}
We take the residual state at the last tokenizer position that overlaps the subject span for each fitting fact. We take states for the same fact from both models, in their assigned prompt languages. Let \(X\) and \(Y\) hold the centered donor and recipient vectors as columns, with means \(\bar{x}\) and \(\bar{y}\). We compute the singular value decomposition of \(YX^\top\) and use the corresponding left and right singular vectors \(U_r\) and \(V_r\) above a relative tolerance of \(10^{-6}\). The map is
\begin{equation}
  T(h)=\bar{y}+\frac{\lVert Y\rVert_F}{\lVert X\rVert_F}
        U_r V_r^\top(h-\bar{x}).
  \label{eq:map}
\end{equation}
We choose among donor depths of 30\% and 60\% and recipient depths of 30\% and 43\%, rounded to whole blocks, using the accuracy of a validation holdout. For HPLT this gives donor blocks \(\{7,14\}\) and recipient blocks \(\{7,10\}\). For Phi-2 it gives \(\{10,19\}\) and \(\{10,14\}\). Blocks are one-indexed. We keep all checkpoints frozen and fit a separate map for each direction.

\Needspace{8\baselineskip}
\subsection{Intervention and scoring}
\begin{figure}[H]
  \centering
  \begin{tikzpicture}[
    font=\small,
    >=Stealth,
    prompt/.style={align=left,text width=3.45cm,anchor=west},
    stage/.style={draw=transferblue!65,fill=transferblue!5,rounded corners=2pt,
      minimum height=9mm,text width=2.35cm,align=center,inner sep=3pt},
    resultlabel/.style={align=center,text width=2.0cm,inner sep=0pt},
    flow/.style={->,semithick,draw=controlgray}
  ]
    \node[prompt] (dp) at (0,0) {\textbf{Donor prompt (EN)}\\The capital of\\\textbf{Germany} is};
    \node[prompt] (rp) at (0,-1.48) {\textbf{Recipient prompt (KO)}\\The capital of\\\textbf{France} is};
    \node[stage] (ds) at (5.25,0) {Read Germany\\subject state};
    \node[stage] (rs) at (5.25,-1.48) {Replace France\\subject state};
    \node[stage] (map) at (8.3,0) {Apply fitted\\map \(T\)};
    \node[stage] (rest) at (8.3,-1.48) {Run remaining\\recipient blocks};
    \node[resultlabel] (score) at (11.2,-1.48) {\textbf{Score Berlin}\\in Korean};
    \draw[flow] (dp.east) -- (ds.west);
    \draw[flow] (rp.east) -- (rs.west);
    \draw[flow] (ds.east) -- (map.west);
    \draw[flow,draw=transferblue] (map.south) -- ++(0,-.26) -| (rs.north);
    \draw[flow] (rs.east) -- (rest.west);
    \draw[flow] (rest.east) -- (score.west);
  \end{tikzpicture}
  \caption{An illustrative factual swap. We replace one recipient state after the selected block. The recipient retains its original text. A successful swap predicts the donor subject's answer in the recipient language. The Korean prompt is shown as an English gloss.}
  \label{fig:swap}
\end{figure}
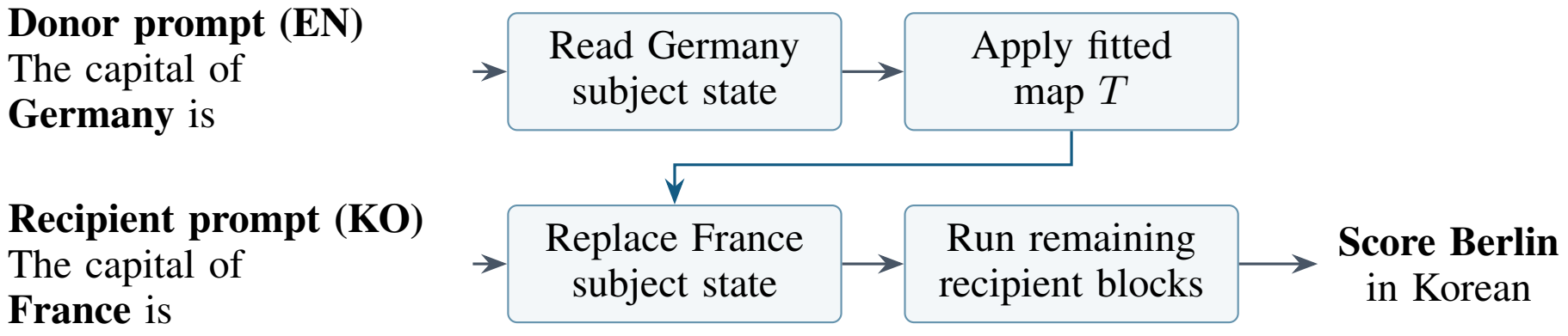

The recipient reads its original prompt up to the selected transformer blocks. We replace that transformer block’s output at the last subject position with the affine transformed donor state, then continue the forward pass (Figure~\ref{fig:swap}). Success requires the recipient’s greedy next-token prediction to perfectly predict the token sequence of the donor’s reference answer in the recipient language, given each preceding reference prefix. This tests the answer string through its final token. One localized reference answer per fact is used for the evaluation.

We compare the fitted map with three controls. A shuffled map permutes the correspondence between donor and recipient fitting states while keeping the layers fixed. We average five independently shuffled maps per direction. A self-swap uses the recipient's own state for the donor subject at the same recipient block and in the recipient language. The unpatched control scores the original prompt against the donor answer. We report paired percentile intervals from 2,000 bootstrap samples of test swaps, conditional on the selected layers and fitted maps. A sensitivity analysis weights relations equally and resamples swaps within each relation.

\subsection{Four-checkpoint comparison}
\label{sec:four_model}

We add GPT-Neo-2.7B, prompted in English \citep{black2021,gao2020}. The four checkpoints jointly recall 6,578 facts in their assigned languages. The second panel has 709 fitting facts, 80 validation swaps, and 1,056 subject-disjoint test swaps across 12 relations. All 12 transfer directions share these partitions.

\paragraph{Affine transfer.}
For each model pair, the transfer scores are computed as an average of the transfer accuracies in both directions. For each English checkpoint we subtract its accuracy with HPLT Korean from its mean accuracy with the other two English checkpoints. We evaluate equivalence of the three English pair scores and of the three gaps. The margin is five percentage points, chosen before scoring the six remaining directions on this panel. We resample whole swaps 10,000 times, keeping scores from every direction together. A difference passes the equivalence check if its paired 90\% interval lies inside the margin \citep{lakens2017}.

\paragraph{Fixed recipients and representation geometry.}
For each English recipient we choose one donor depth fraction and one recipient block by mean validation accuracy across its three donors. We fit one affine map per donor and hold the recipient checkpoint, prompt, and patch block fixed. We also measure debiased linear centered kernel alignment (CKA) on the 2,112 unpatched subject states per checkpoint at 30\%, 43\%, and 60\% of network depth \citep{kornblith2019}. We compare mean CKA across English pairs with mean CKA across pairs involving Korean. Within-relation shuffles preserve the prompt relation and break subject correspondence. Appendix~\ref{app:four_model} gives the inference details.

\Needspace{12\baselineskip}
\section{Results}
\label{sec:results}

\subsection{Passage overlap and language composition}
\textbf{Exact passage overlap is 1.84\% of Korean-split text.} Of the 89.20 billion normalized characters in the Korean split, 1.64 billion fall inside a 100-character window also found in the 4.39 billion English records. At least one window matches 8.50\% of Korean-split documents (3,305,449 of 38,866,835). Within the Korean split’s English-labeled segments, matching windows cover 36.04\% of normalized characters.

Table~\ref{tab:language_composition} shows the language composition of each split. English accounts for 2.05\% of characters in the Korean split, and Korean accounts for 0.014\% of characters in the English split.

\begin{table}[!ht]
  \centering
  \caption{Language composition of the two HPLT source splits, as a percentage of text characters under HPLT's automatic segment labels.}
  \label{tab:language_composition}
  \begin{tabular}{@{}lrrrr@{}}
    \toprule
    Source split & English & Korean & Other & Unclassified \\
    \midrule
    English & 97.983 & 0.014 & 1.919 & 0.085 \\
    Korean  & 2.052 & 96.436 & 1.088 & 0.424 \\
    \bottomrule
  \end{tabular}
\end{table}

\subsection{Factual transfer on matched swaps}
For the two HPLT checkpoints, affine alignment reaches 37.9\% from English to Korean and 34.6\% in reverse (Table~\ref{tab:hplt_transfer}). The gains over shuffled maps are 33.2 and 31.7 percentage points. With equal weight by relation, the gains are 16.1 and 17.7 points. All six directions beat their shuffled controls under both weightings.

\paragraph{Comparison with the English-only baseline.}
Using HPLT Korean in place of HPLT English lowers transfer by 20.4 points with Phi-2 as donor (95\% CI [17.2, 23.5]) and 15.3 points with Phi-2 as recipient (95\% CI [12.8, 17.8]). The latter comparison uses the same Phi-2 block. Averaging over directions, the gaps from the English-only baseline are 16.0 points for the HPLT pair and 17.8 for Phi-2 paired with HPLT Korean. The overall gap is 16.9 points (95\% CI [15.0, 19.0]), or 14.7 with equal relation weights.

\begin{table}[!ht]
  \centering
  \caption{Factual transfer accuracy (\%) on the same 1,200 swaps in all six directions. EN and KO denote the HPLT English and Korean checkpoints. Blocks are donor \(\to\) recipient. Each gain compares the affine map with five shuffled maps on the same swaps, in percentage points with a paired 95\% bootstrap interval.}
  \label{tab:hplt_transfer}
  \begin{tabular}{@{}lrrrrrl@{}}
    \toprule
    Direction & Blocks & Affine & Shuffle & Self-swap & Unpatched & Gain [95\% CI] \\
    \midrule
    \multicolumn{7}{@{}l}{\textit{English-only baseline}} \\
    Phi-2 \(\to\) EN & \(19\to10\) & 56.6 & 2.9 & 60.7 & 0.0 & 53.7 [51.1, 56.5] \\
    EN \(\to\) Phi-2 & \(14\to14\) & 48.0 & 3.3 & 58.1 & 0.0 & 44.8 [42.2, 47.7] \\
    \addlinespace
    \multicolumn{7}{@{}l}{\textit{Cross-language transfer}} \\
    EN \(\to\) KO & \(14\to10\) & 37.9 & 4.7 & 38.3 & 1.1 & 33.2 [30.4, 35.9] \\
    KO \(\to\) EN & \(14\to10\) & 34.6 & 2.9 & 60.7 & 0.0 & 31.7 [29.2, 34.6] \\
    Phi-2 \(\to\) KO & \(10\to7\) & 36.2 & 5.4 & 31.3 & 1.1 & 30.8 [28.1, 33.5] \\
    KO \(\to\) Phi-2 & \(14\to14\) & 32.8 & 4.3 & 58.1 & 0.0 & 28.5 [26.1, 31.1] \\
    \bottomrule
  \end{tabular}
\end{table}

\subsection{The English checkpoints align more closely with one another}
\label{sec:four_results}

On the four-checkpoint panel, bidirectional averages for the three English pairs range from 59.2\% to 61.3\%. Each English checkpoint transfers less accurately with HPLT Korean, with gaps of 15.9 to 17.9 points (Table~\ref{tab:four_model_gaps}). All pairwise differences among the English pair scores and among the three gaps pass the five-point equivalence check. The gaps remain positive when each relation receives equal weight.

\begin{table}[!ht]
  \centering
  \small
  \caption{Affine transfer on the same 1,056 swaps. The top panel gives accuracy (\%) by donor and recipient. The bottom panel averages both directions with the other English checkpoints or with HPLT Korean. Both gaps report English minus Korean in percentage points with paired 95\% intervals. The fixed-recipient gap uses the named checkpoint as the recipient.}
  \label{tab:four_model_gaps}
  \begin{tabular*}{\linewidth}{@{\extracolsep{\fill}}lrrrr@{}}
    \toprule
    & \multicolumn{4}{c}{Recipient checkpoint} \\
    \cmidrule(l){2-5}
    Donor checkpoint & HPLT English & Phi-2 & GPT-Neo & HPLT Korean \\
    \midrule
    HPLT English & ---  & 56.5 & 55.4 & 45.1 \\
    Phi-2        & 66.0 & ---  & 60.4 & 48.3 \\
    GPT-Neo      & 63.4 & 58.0 & ---  & 47.6 \\
    HPLT Korean  & 39.8 & 40.3 & 37.7 & ---  \\
    \bottomrule
  \end{tabular*}
  \par\smallskip
  \begin{tabular*}{\linewidth}{@{\extracolsep{\fill}}lrrll@{}}
    \toprule
    English checkpoint & Avg. with English & Avg. with Korean & Transfer gap & Fixed-recipient gap \\
    \midrule
    HPLT English & 60.3 & 42.4 & 17.9 [15.7, 20.1] & 25.0 [22.2, 27.8] \\
    Phi-2        & 60.2 & 44.3 & 15.9 [13.8, 18.1] & 16.3 [13.7, 18.9] \\
    GPT-Neo      & 59.3 & 42.7 & 16.6 [14.4, 18.8] & 19.6 [16.8, 22.3] \\
    \bottomrule
  \end{tabular*}
\end{table}

The gap persists for every English recipient under the fixed-block control. Korean donor states yield 16.3 to 25.0 points lower accuracy than English donor states into the same recipient.

\Needspace{5\baselineskip}
Every English pair has higher CKA than every pair involving HPLT Korean at all three depths (Table~\ref{tab:four_model_cka}). Averaged across depths, CKA is 0.587 within English and 0.345 for pairs involving Korean, a difference of 0.242 (95\% CI [0.231, 0.253]). The within-relation shuffle yields a mean gap of 0.126 (permutation \(p = 0.005\) for the observed gap).

\begin{table}[!ht]
  \centering
  \small
  \caption{Debiased linear CKA on 2,112 unpatched factual subject states per checkpoint. Higher scores indicate more similar arrangements of the same subjects.}
  \label{tab:four_model_cka}
  \begin{tabular*}{\linewidth}{@{\extracolsep{\fill}}lrrr@{}}
    \toprule
    & \multicolumn{3}{c}{Relative network depth} \\
    \cmidrule(l){2-4}
    Checkpoint pair & 30\% & 43\% & 60\% \\
    \midrule
    HPLT English and Phi-2       & 0.451 & 0.740 & 0.810 \\
    HPLT English and GPT-Neo     & 0.263 & 0.529 & 0.677 \\
    Phi-2 and GPT-Neo            & 0.503 & 0.592 & 0.717 \\
    \addlinespace
    HPLT English and HPLT Korean & 0.134 & 0.385 & 0.519 \\
    Phi-2 and HPLT Korean        & 0.201 & 0.419 & 0.526 \\
    GPT-Neo and HPLT Korean      & 0.142 & 0.309 & 0.466 \\
    \bottomrule
  \end{tabular*}
\end{table}

\subsection{Cross-language recall}
The HPLT Korean checkpoint recalls 320 of 1,200 donor facts when prompted in English. On the 880 swaps where it misses the English answer, transfer from its Korean prompt still reaches 27.4\% into HPLT English and 24.0\% into Phi-2, compared with 1.9\% and 2.8\% with shuffled maps. HPLT English and Phi-2 answer only four and five of the 1,200 donor facts in Korean, respectively.

\Needspace{8\baselineskip}
\section{Discussion and limitations}
\label{sec:limits}

Factual states transfer between the HPLT checkpoints even though exact shared passages cover only 1.84\% of the Korean source text. That figure measures verbatim overlap in the released sources. Exposure in the actual training samples, shorter overlaps, and the same facts expressed in different words or languages remain unmeasured. The scripts for the Korean and English languages are Hangul and Latin, respectively. Because Hangul and Latin do not share common tokens, tokenized sequences of English and Korean will always be unique regardless of content. Additionally, English and Korean also differ in language structure. The English language follows a subject-verb-object ordering and includes prepositions, while the Korean language uses a subject-object-verb ordering and includes particles attached after the noun. This may contribute to why the three English checkpoints show greater mutual compatibility in both their factual subject geometry and their ability to use each other’s states. Model, training language, corpus, and prompt language can all contribute to that gap. Estimating the effect of shared text requires otherwise matched training runs with different amounts of overlap. Additionally, cross-language experiments are conducted on a single Korean language model and should not be viewed as independent replications of the cross-language gap.

\Needspace{6\baselineskip}
We verify that each participating checkpoint can already recall the test facts in its assigned language. A successful swap can therefore carry subject information that the recipient uses to retrieve an answer it already knows. The name-only and wrong-donor controls on Kanana and Apertus are consistent with this interpretation (Appendix~\ref{app:replication}). For the native-language relation, aligning subjects that share an answer preserves much of the transfer even when individual subject correspondence is broken (Appendix~\ref{app:answer_classes}). The shared subject and answer signals can both contribute.

The joint recall screens retain 6.6\% and 5.7\% of candidate facts on the three- and four-checkpoint panels, respectively. Both panels have uneven relation mixes and use canonical answer scoring. The intervals capture variation across swaps for the specific checkpoints and subject splits. In the matched Kanana--Apertus follow-up, changing the map or the subject split can change the sign of the same-language advantage. That result limits how far the English--Korean gap generalizes across settings.

\section{Conclusion}

Plato’s Key transfers factual subject states between English and Korean checkpoints whose documents share a limited fraction of verbatim text and whose sources are predominantly in different languages with distinct script structures. Across three English checkpoints, transfer is higher between English models and scores drop by similar amounts when transfer accuracy is tested between the three English models and HPLT Korean. Centered Kernel Alignment scores are similarly high among English checkpoints. This shows that English models encode the same factual subjects in more similar internal geometries compared to the Korean model. The contribution of shared text and language exposure to this pattern remains open.

\clearpage
\phantomsection
\addcontentsline{toc}{section}{References}
\begingroup
\small\raggedright
\setlength{\bibsep}{3pt plus 1pt}
\bibliographystyle{plainnat}
\bibliography{paper_refs}

\begin{thebibliography}{34}
\providecommand{\natexlab}[1]{#1}
\providecommand{\url}[1]{\texttt{#1}}
\expandafter\ifx\csname urlstyle\endcsname\relax
  \providecommand{\doi}[1]{doi: #1}\else
  \providecommand{\doi}{doi: \begingroup \urlstyle{rm}\Url}\fi

\bibitem[Artetxe et~al.(2020)Artetxe, Ruder, and Yogatama]{artetxe2020}
Mikel Artetxe, Sebastian Ruder, and Dani Yogatama.
\newblock On the cross-lingual transferability of monolingual representations.
\newblock In \emph{Proceedings of the 58th Annual Meeting of the {A}ssociation
  for {C}omputational {L}inguistics}, pages 4623--4637, 2020.
\newblock URL \url{https://aclanthology.org/2020.acl-main.421/}.

\bibitem[Bansal et~al.(2021)Bansal, Nakkiran, and Barak]{bansal2021}
Yamini Bansal, Preetum Nakkiran, and Boaz Barak.
\newblock Revisiting model stitching to compare neural representations.
\newblock In \emph{Advances in Neural Information Processing Systems},
  volume~34, 2021.
\newblock URL \url{https://arxiv.org/abs/2106.07682}.

\bibitem[Black et~al.(2021)Black, Gao, Wang, Leahy, and Biderman]{black2021}
Sid Black, Leo Gao, Phil Wang, Connor Leahy, and Stella Biderman.
\newblock {GPT-Neo}: Large scale autoregressive language modeling with
  {Mesh-TensorFlow}.
\newblock Zenodo, 2021.
\newblock URL \url{https://doi.org/10.5281/zenodo.5297715}.

\bibitem[Burchell et~al.(2025)Burchell, de~Gibert, Arefyev, Aulamo,
  Ba{\~n}{\'o}n, Chen, Fedorova, Guillou, Haddow, Haji{\v{c}}, Helcl,
  Henriksson, Klimaszewski, Komulainen, Kutuzov, Kyt{\"o}niemi, Laippala,
  M{\ae}hlum, Malik, Mehryary, Mikhailov, Moghe, Myntti, O'Brien, Oepen, Pal,
  Piha, Pyysalo, Ram{\'i}rez-S{\'a}nchez, Samuel, Stepachev, Tiedemann,
  Vari{\v{s}}, Vojt{\v{e}}chov{\'a}, and Zaragoza-Bernabeu]{burchell2025}
Laurie Burchell, Ona de~Gibert, Nikolay Arefyev, Mikko Aulamo, Marta
  Ba{\~n}{\'o}n, Pinzhen Chen, Mariia Fedorova, Liane Guillou, Barry Haddow,
  Jan Haji{\v{c}}, Jind{\v{r}}ich Helcl, Erik Henriksson, Mateusz Klimaszewski,
  Ville Komulainen, Andrey Kutuzov, Joona Kyt{\"o}niemi, Veronika Laippala,
  Petter M{\ae}hlum, Bhavitvya Malik, Farrokh Mehryary, Vladislav Mikhailov,
  Nikita Moghe, Amanda Myntti, Dayy{\'a}n O'Brien, Stephan Oepen, Proyag Pal,
  Jousia Piha, Sampo Pyysalo, Gema Ram{\'i}rez-S{\'a}nchez, David Samuel, Pavel
  Stepachev, J{\"o}rg Tiedemann, Du{\v{s}}an Vari{\v{s}}, Tereza
  Vojt{\v{e}}chov{\'a}, and Jaume Zaragoza-Bernabeu.
\newblock An expanded massive multilingual dataset for high-performance
  language technologies ({HPLT}).
\newblock In \emph{Proceedings of the 63rd Annual Meeting of the Association
  for Computational Linguistics (Volume 1: Long Papers)}, pages 17452--17485,
  2025.
\newblock \doi{10.18653/v1/2025.acl-long.854}.
\newblock URL \url{https://aclanthology.org/2025.acl-long.854/}.

\bibitem[Chang et~al.(2022)Chang, Tu, and Bergen]{chang2022}
Tyler~A. Chang, Zhuowen Tu, and Benjamin~K. Bergen.
\newblock The geometry of multilingual language model representations.
\newblock In \emph{Proceedings of the 2022 Conference on Empirical Methods in
  Natural Language Processing}, pages 119--136, 2022.
\newblock URL \url{https://aclanthology.org/2022.emnlp-main.9/}.

\bibitem[Cheng et~al.(2026)Cheng, Liu, Yau, and R{\'e}]{cheng2026}
Vivien Cheng, Jerry Liu, Morris Yau, and Chris R{\'e}.
\newblock Plato's key.
\newblock Stanford Hazy Research, 2026.
\newblock URL
  \url{https://hazyresearch.stanford.edu/blog/2026-11-25-platos-key}.

\bibitem[Conneau et~al.(2020)Conneau, Wu, Li, Zettlemoyer, and
  Stoyanov]{conneau2020}
Alexis Conneau, Shijie Wu, Haoran Li, Luke Zettlemoyer, and Veselin Stoyanov.
\newblock Emerging cross-lingual structure in pretrained language models.
\newblock In \emph{Proceedings of the 58th Annual Meeting of the {A}ssociation
  for {C}omputational {L}inguistics}, pages 6022--6034, 2020.
\newblock URL \url{https://aclanthology.org/2020.acl-main.536/}.

\bibitem[Elazar et~al.(2021)Elazar, Kassner, Ravfogel, Ravichander, Hovy,
  Sch{\"u}tze, and Goldberg]{elazar2021}
Yanai Elazar, Nora Kassner, Shauli Ravfogel, Abhilasha Ravichander, Eduard
  Hovy, Hinrich Sch{\"u}tze, and Yoav Goldberg.
\newblock Measuring and improving consistency in pretrained language models.
\newblock \emph{Transactions of the Association for Computational Linguistics},
  9:\penalty0 1012--1031, 2021.
\newblock URL \url{https://aclanthology.org/2021.tacl-1.60/}.

\bibitem[{EleutherAI}(2023)]{eleutherpolyglotcard}
{EleutherAI}.
\newblock {Polyglot-Ko-3.8B} model card, 2023.
\newblock URL \url{https://huggingface.co/EleutherAI/polyglot-ko-3.8b}.

\bibitem[Fierro and S{\o}gaard(2022)]{fierro2022}
Constanza Fierro and Anders S{\o}gaard.
\newblock Factual consistency of multilingual pretrained language models.
\newblock In \emph{Findings of the {A}ssociation for {C}omputational
  {L}inguistics: {ACL} 2022}, pages 3046--3052, 2022.
\newblock URL \url{https://aclanthology.org/2022.findings-acl.240/}.

\bibitem[Fierro et~al.(2025)Fierro, Foroutan, Elliott, and
  S{\o}gaard]{fierro2025}
Constanza Fierro, Negar Foroutan, Desmond Elliott, and Anders S{\o}gaard.
\newblock How do multilingual language models remember facts?
\newblock In \emph{Findings of the {A}ssociation for {C}omputational
  {L}inguistics: {ACL} 2025}, pages 16052--16106, 2025.
\newblock URL \url{https://aclanthology.org/2025.findings-acl.827/}.

\bibitem[Gao et~al.(2020)Gao, Biderman, Black, Golding, Hoppe, Foster, Phang,
  He, Thite, Nabeshima, Presser, and Leahy]{gao2020}
Leo Gao, Stella Biderman, Sid Black, Laurence Golding, Travis Hoppe, Charles
  Foster, Jason Phang, Horace He, Anish Thite, Noa Nabeshima, Shawn Presser,
  and Connor Leahy.
\newblock The {Pile}: An {800GB} dataset of diverse text for language modeling.
\newblock arXiv preprint arXiv:2101.00027, 2020.
\newblock URL \url{https://arxiv.org/abs/2101.00027}.

\bibitem[Geiger et~al.(2024)Geiger, Wu, Potts, Icard, and Goodman]{geiger2024}
Atticus Geiger, Zhengxuan Wu, Christopher Potts, Thomas Icard, and Noah
  Goodman.
\newblock Finding alignments between interpretable causal variables and
  distributed neural representations.
\newblock In \emph{Conference on Causal Learning and Reasoning}, volume 236 of
  \emph{Proceedings of Machine Learning Research}, pages 160--187. PMLR, 2024.
\newblock URL \url{https://proceedings.mlr.press/v236/geiger24a.html}.

\bibitem[{HPLT}(2025{\natexlab{a}})]{hpltcleanedcard}
{HPLT}.
\newblock {HPLT} 2.0 {Cleaned} dataset card, 2025{\natexlab{a}}.
\newblock URL \url{https://huggingface.co/datasets/HPLT/HPLT2.0_cleaned}.

\bibitem[{HPLT}(2025{\natexlab{b}})]{hpltenglishcard}
{HPLT}.
\newblock {HPLT} v2.0 {Cleaned} english reference model card,
  2025{\natexlab{b}}.
\newblock URL \url{https://huggingface.co/HPLT/hplt2c_eng_checkpoints}.

\bibitem[{HPLT}(2025{\natexlab{c}})]{hpltkoreancard}
{HPLT}.
\newblock {HPLT} v2.0 {Cleaned} korean reference model card,
  2025{\natexlab{c}}.
\newblock URL \url{https://huggingface.co/HPLT/hplt2c_kor_checkpoints}.

\bibitem[{HPLT and OpenEuroLLM}(2025)]{hpltrelease2025}
{HPLT and OpenEuroLLM}.
\newblock Release of 38 monolingual 2.15b {LLMs} trained on {HPLT} v2, 2025.
\newblock URL
  \url{https://www.openeurollm.eu/blog/hplt-oellm-38-reference-models}.

\bibitem[Huh et~al.(2024)Huh, Cheung, Wang, and Isola]{huh2024}
Minyoung Huh, Brian Cheung, Tongzhou Wang, and Phillip Isola.
\newblock Position: The platonic representation hypothesis.
\newblock In \emph{International Conference on Machine Learning}, volume 235 of
  \emph{Proceedings of Machine Learning Research}, pages 20617--20642. PMLR,
  2024.
\newblock URL \url{https://proceedings.mlr.press/v235/huh24a.html}.

\bibitem[Javaheripi and Bubeck(2023)]{javaheripi2023}
Mojan Javaheripi and S{\'e}bastien Bubeck.
\newblock Phi-2: The surprising power of small language models.
\newblock Microsoft Research, 2023.
\newblock URL
  \url{https://www.microsoft.com/en-us/research/blog/phi-2-the-surprising-power-of-small-language-models/}.

\bibitem[{Kakao Corp.}(2026)]{kanana2026}
{Kakao Corp.}
\newblock {Kanana-2-3B-Base} model card, 2026.
\newblock URL \url{https://huggingface.co/kakaocorp/kanana-2-3b-base}.

\bibitem[Kassner et~al.(2021)Kassner, Dufter, and Sch{\"u}tze]{kassner2021}
Nora Kassner, Philipp Dufter, and Hinrich Sch{\"u}tze.
\newblock Multilingual {LAMA}: Investigating knowledge in multilingual
  pretrained language models.
\newblock In \emph{Proceedings of the 16th Conference of the {E}uropean Chapter
  of the {A}ssociation for {C}omputational {L}inguistics: Main Volume}, pages
  3250--3258, 2021.
\newblock URL \url{https://aclanthology.org/2021.eacl-main.284/}.

\bibitem[Ko et~al.(2023)Ko, Yang, Ryu, Choi, Yang, Hyun, Park, and
  Park]{ko2023}
Hyunwoong Ko, Kichang Yang, Minho Ryu, Taekyoon Choi, Seungmu Yang, Jiwung
  Hyun, Sungho Park, and Kyubyong Park.
\newblock A technical report for {Polyglot-Ko}: Open-source large-scale korean
  language models.
\newblock arXiv preprint arXiv:2306.02254, 2023.
\newblock URL \url{https://arxiv.org/abs/2306.02254}.

\bibitem[Kornblith et~al.(2019)Kornblith, Norouzi, Lee, and
  Hinton]{kornblith2019}
Simon Kornblith, Mohammad Norouzi, Honglak Lee, and Geoffrey Hinton.
\newblock Similarity of neural network representations revisited.
\newblock In \emph{International Conference on Machine Learning}, volume~97 of
  \emph{Proceedings of Machine Learning Research}, pages 3519--3529. PMLR,
  2019.
\newblock URL \url{https://proceedings.mlr.press/v97/kornblith19a.html}.

\bibitem[Lakens(2017)]{lakens2017}
Dani{\"e}l Lakens.
\newblock Equivalence tests: A practical primer for \(t\) tests, correlations,
  and meta-analyses.
\newblock \emph{Social Psychological and Personality Science}, 8\penalty0
  (4):\penalty0 355--362, 2017.
\newblock \doi{10.1177/1948550617697177}.
\newblock URL \url{https://doi.org/10.1177/1948550617697177}.

\bibitem[Meng et~al.(2022)Meng, Bau, Andonian, and Belinkov]{meng2022}
Kevin Meng, David Bau, Alex Andonian, and Yonatan Belinkov.
\newblock Locating and editing factual associations in {GPT}.
\newblock In \emph{Advances in Neural Information Processing Systems},
  volume~35, pages 17359--17372, 2022.
\newblock URL \url{https://arxiv.org/abs/2202.05262}.

\bibitem[{Microsoft}(2023)]{microsoftphi2card}
{Microsoft}.
\newblock {Phi-2} model card, 2023.
\newblock URL \url{https://huggingface.co/microsoft/phi-2}.

\bibitem[Petroni et~al.(2019)Petroni, Rockt{\"a}schel, Riedel, Lewis, Bakhtin,
  Wu, and Miller]{petroni2019}
Fabio Petroni, Tim Rockt{\"a}schel, Sebastian Riedel, Patrick Lewis, Anton
  Bakhtin, Yuxiang Wu, and Alexander Miller.
\newblock Language models as knowledge bases?
\newblock In \emph{Proceedings of the 2019 Conference on Empirical Methods in
  Natural Language Processing and the 9th International Joint Conference on
  Natural Language Processing ({EMNLP}-{IJCNLP})}, pages 2463--2473, 2019.
\newblock URL \url{https://aclanthology.org/D19-1250/}.

\bibitem[Pires et~al.(2019)Pires, Schlinger, and Garrette]{pires2019}
Telmo Pires, Eva Schlinger, and Dan Garrette.
\newblock How multilingual is multilingual {BERT}?
\newblock In \emph{Proceedings of the 57th Annual Meeting of the {A}ssociation
  for {C}omputational {L}inguistics}, pages 4996--5001, 2019.
\newblock URL \url{https://aclanthology.org/P19-1493/}.

\bibitem[{Project Apertus} et~al.(2025)]{apertus2025}
{Project Apertus} et~al.
\newblock Apertus: Democratizing open and compliant {LLMs} for global language
  environments.
\newblock arXiv preprint arXiv:2509.14233, 2025.
\newblock URL \url{https://arxiv.org/abs/2509.14233}.

\bibitem[Schleimer et~al.(2003)Schleimer, Wilkerson, and Aiken]{schleimer2003}
Saul Schleimer, Daniel~S. Wilkerson, and Alex Aiken.
\newblock Winnowing: Local algorithms for document fingerprinting.
\newblock In \emph{Proceedings of the 2003 ACM SIGMOD International Conference
  on Management of Data}, pages 76--85, 2003.
\newblock \doi{10.1145/872757.872770}.
\newblock URL
  \url{https://theory.stanford.edu/~aiken/publications/papers/sigmod03.pdf}.

\bibitem[Tiedemann(2012)]{tiedemann2012}
J{\"o}rg Tiedemann.
\newblock Parallel data, tools and interfaces in {OPUS}.
\newblock In \emph{Language Resources and Evaluation Conference}, pages
  2214--2218, 2012.
\newblock URL \url{https://aclanthology.org/L12-1246/}.

\bibitem[Vrande{\v{c}}i{\'c} and Kr{\"o}tzsch(2014)]{vrandecic2014}
Denny Vrande{\v{c}}i{\'c} and Markus Kr{\"o}tzsch.
\newblock Wikidata: A free collaborative knowledgebase.
\newblock \emph{Communications of the ACM}, 57\penalty0 (10):\penalty0 78--85,
  2014.
\newblock \doi{10.1145/2629489}.
\newblock URL \url{https://doi.org/10.1145/2629489}.

\bibitem[Wang et~al.(2025)Wang, Adel, Lange, Liu, Nie, Str{\"o}tgen, and
  Schuetze]{wang2025}
Mingyang Wang, Heike Adel, Lukas Lange, Yihong Liu, Ercong Nie, Jannik
  Str{\"o}tgen, and Hinrich Schuetze.
\newblock Lost in multilinguality: Dissecting cross-lingual factual
  inconsistency in transformer language models.
\newblock In \emph{Proceedings of the 63rd Annual Meeting of the {A}ssociation
  for {C}omputational {L}inguistics (Volume 1: Long Papers)}, pages 5075--5094,
  2025.
\newblock URL \url{https://aclanthology.org/2025.acl-long.253/}.

\bibitem[Zhou et~al.(2026)Zhou, Salhan, Arnett, and Korhonen]{zhou2026}
Ej~Zhou, Suchir Salhan, Catherine Arnett, and Anna Korhonen.
\newblock Cross-lingual alignment without joint training: Do monolingual
  language models converge on universal representations?
\newblock arXiv preprint arXiv:2608.27115, 2026.
\newblock URL \url{https://arxiv.org/abs/2608.27115}.

\end{thebibliography}
\endgroup

\clearpage
\appendix

\section{HPLT audit and evaluation records}
\label{app:hplt}

\paragraph{Frozen sources.}
We use the HPLT 2.0 Cleaned Parquet release. We pin \texttt{HPLT/HPLT2.0\_cleaned} to revision \nolinkurl{d1324a5283f762ee62c2a5c81de08fc6450ea540}. The staged files cover all 160 English groups and the Korean split, for 10.93~TB of compressed input. Failed reads are retried from a local copy or a fresh download checked against the published SHA-256.

\begin{table}[!ht]
  \centering
  \small
  \caption{Hugging Face checkpoint pins for the HPLT experiments.}
  \label{tab:hplt_checkpoints}
  \begin{tabular}{@{}ll@{}}
    \toprule
    Repository & Revision \\
    \midrule
    \texttt{HPLT/hplt2c\_eng\_checkpoints} & \texttt{34ee53841a7d38ac46d386e57957d217b108b8fd} \\
    \texttt{HPLT/hplt2c\_kor\_checkpoints} & \texttt{5494e10302f285d3cc4d9812fbeee54f9d54ce9f} \\
    \texttt{microsoft/phi-2} & \texttt{810d367871c1d460086d9f82db8696f2e0a0fcd0} \\
    \texttt{EleutherAI/gpt-neo-2.7B} & \texttt{e24fa291132763e59f4a5422741b424fb5d59056} \\
    \bottomrule
  \end{tabular}
\end{table}

\paragraph{Exact passage matching.}
We use winnowing \citep{schleimer2003} to select the rightmost minimum hash among each run of 61 overlapping 40-character seeds. We pair each selected seed with 30 adjacent characters on either available side. Two identical 100-character windows contain the same selected seed and share at least one complete 30-character flank. Bloom filters retain candidate contexts for these keys, and direct text comparison verifies the full 100-character match. We group verified intervals by Korean document and measure their union. The archived overlap counts include 1,642,617,656 matched characters out of 89,204,100,445 normalized Korean-split characters.

\paragraph{Audit execution.}
The Modal scan workers request one CPU core and 11--24~GiB of memory. The 512 exact-match tasks each request two cores and 6--48~GiB. The resumed audit took 76 minutes, including reuse of saved partitions and the final match reduction. This excludes the initial scan attempt, staging, and Korean index construction.

\paragraph{Transfer execution and artifacts.}
The screening and evaluation workers each use one NVIDIA L40S (48~GB), bfloat16 inference, and batch size 24. Screening takes 138.1 and 133.5 worker seconds for HPLT English and Korean, respectively, and 123.0 seconds for Phi-2. The six-direction evaluation reuses the HPLT recall masks and takes 102.2 worker seconds. The panel and shuffle seed is 28 and the bootstrap seed is 27. Inference uses the software versions listed in Appendix~\ref{app:repro}. The HPLT source card lists CC0 and both model cards list Apache~2.0 \citep{hpltcleanedcard,hpltenglishcard,hpltkoreancard}.

The supplement includes the corpus scan and transfer runners, both corpus audit reports, the ordered test IDs, and per-swap outcomes for the affine maps and controls. The analysis regenerates the transfer summary and confidence intervals from those outputs. The exact candidate pool for rerunning inference is held in private storage and pinned by SHA-256 (Appendix~\ref{app:repro}).

\paragraph{Two-checkpoint HPLT panel.}
With the recall screen restricted to the HPLT checkpoints, 9,862 facts pass and yield 740 fitting facts, 99 validation swaps, and 1,200 test swaps across 15 relations. Transfer reaches 34.8\% from English to Korean and 36.0\% in reverse, against 5.3\% and 4.1\% with shuffled maps. The six-direction comparison in Table~\ref{tab:hplt_transfer} uses the joint three-checkpoint panel.

\clearpage
\section{Four-checkpoint alignment details}
\label{app:four_model}

\paragraph{Panel replay.}
The first four-checkpoint run scores GPT-Neo with each of the other three checkpoints. We replay its fitting, validation, and test IDs to score the remaining six directions. The replay checks the dataset hash, the model pins, joint recall on the saved facts, and subject disjointness across the three partitions. Both runs use the same scoring protocol and an NVIDIA L40S with batch size 24. Capturing states once per run supports both the fixed-recipient test and the CKA comparison.

\paragraph{Fixed depth and uncertainty.}
Validation selects the 60\% donor depth for all three English recipients, with block 10 in HPLT English and block 14 in Phi-2 and GPT-Neo. We use paired percentile bootstrap intervals for the transfer and fixed-recipient contrasts. For CKA, we average the English-minus-Korean difference equally over depths and use a delete-group jackknife with 24 blocks of whole swaps to estimate its interval. In each of 199 permutations we shuffle subjects independently for each checkpoint within each relation and carry the same permutation across depths. The supplement includes the per-swap transfer results, the six equivalence comparisons, and the per-pair CKA estimates and shuffle means. The three stages take 67.6, 100.7, and 0.7 worker seconds after activation capture.

\clearpage

\section{Data, scoring, and run details}
\label{app:repro}

\paragraph{Candidate construction and historical pairing.}
The pool contains 8,208 facts from mLAMA~1.1 and 106,295 additional Wikidata facts. The QLever query retrieves up to 9,000 rows per property, ranking subjects with at least twelve Wikimedia sitelinks by descending count. It requires both labels in each language. We keep a single-answer record per subject and relation, preferring mLAMA where sources overlap. Labels are at most 100 characters, Korean labels contain Hangul, and the answer is absent from the subject label. We use one template per relation and language.

In their assigned languages, GPT-Neo, Phi-2, and Polyglot-Ko recall 19,097, 21,248, and 21,261 candidates, respectively. We reserve 680 jointly recalled subject IDs for fitting and 300 for validation. Pairing excludes any recipient prompt containing the donor answer, invalid answer boundaries, and reference answers that are token prefixes of one another. It interleaves relation streams and caps each relation at one quarter of the requested split size. Validation ties go to the first layer pair, testing shallower layers first.

\paragraph{Execution and analysis.}
We jointly tokenize the prompt and reference and feed the prompt plus all but the final reference token through a causal mask. We run bfloat16 inference with batch size 24 on one NVIDIA L40S (48~GB) and fit the map in float32. The environment uses Python~3.11, PyTorch~2.8.0, Transformers~4.57.1, NumPy~2.2.6, and Accelerate~1.11.0. Seeds are 28 for sampling and shuffling and 27 for resampling. The archived language stage took 358 seconds including setup and orchestration. Table~\ref{tab:checkpoints} provides checkpoint pins. Per-swap differences are averaged and bootstrapped at the 2.5th and 97.5th percentiles. Table~\ref{tab:relations} marks the five exploratory language relations.

\begin{table}[!ht]
  \centering
  \small
  \caption{Checkpoint revisions on Hugging Face.}
  \label{tab:checkpoints}
  \begin{tabular}{@{}ll@{}}
    \toprule
    Repository & Revision \\
    \midrule
    \HistoricalCheckpointRows
    \bottomrule
  \end{tabular}
\end{table}

\paragraph{Asset terms and availability.}
GPT-Neo and Phi-2 use MIT and Polyglot-Ko uses Apache~2.0. Wikidata structured statements use \href{https://www.wikidata.org/wiki/Wikidata:Licensing}{CC0}. The \href{https://huggingface.co/datasets/cis-lmu/m_lama}{mLAMA data card} lists upstream terms including CC BY-NC~4.0 for LAMA and CC BY-SA~4.0 for T-REx. A fresh query can return a different pool. The frozen candidate file is held in private storage with SHA-256
\nolinkurl{4b734c77d489f0fc3154627ab16c630f217ff838050a6623787ad8d04c5b4d98}.

The anonymized audit package records calibration and test IDs, saved per-swap affine and shuffle hits, and scripts that regenerate tables and bootstrap intervals. The original log retains aggregate self-swap and fixed-checkpoint results.

\paragraph{Coverage and model selection.}
Of the 93,301 candidates, Kanana recalls 30,125 in English and 12,446 in Korean. Apertus recalls 18,470 in English and 22,072 in Korean. The intersection of all four sets is 2,374. The held-out set covers capital (22 swaps), continent (29), headquarters (52), country (66), official language (120), and native language (120). We use one NVIDIA L40S per pair worker with bfloat16 inference and batch size 32. The archive records exact checkpoint revisions and worker timing. Kanana uses the Kanana Open License and Apertus uses Apache~2.0. The 1.7B Qwen--EuroLLM comparison yields 1,032 jointly recalled facts and two retained relations. Replacing Qwen with the 4B checkpoint yields 85 jointly recalled facts and zero retained relations. The coverage rule requires at least three relations with 20 or more swaps.

The logged bilingual and breadth follow-up jobs total 0.98 L40S worker-hours, including worker setup. The direct and answer-class follow-up used \AnswerControlSeconds{} seconds on one additional L40S worker. Earlier development and preempted attempts with missing timings are outside these totals.

\clearpage
\section{Historical model comparisons}
\label{app:historical}

\subsection{Models and factual swaps}
We use three frozen decoder-only checkpoints. GPT-Neo-2.7B was pretrained on The Pile, whose authors estimate that roughly 97.4\% of the corpus is English \citep{black2021,gao2020}. Phi-2 used synthetic text and filtered data from Falcon RefinedWeb and SlimPajama \citep{javaheripi2023,microsoftphi2card}. Polyglot-Ko-3.8B used a private 863 GB corpus made up chiefly of Korean blog posts and news \citep{ko2023,eleutherpolyglotcard}. We prompt GPT-Neo and Phi-2 in English and Polyglot-Ko in Korean for these comparisons.

We join English and Korean mLAMA examples by Wikidata subject, relation, and answer IDs and expand the pool with bilingual Wikidata labels and property records \citep{kassner2021,vrandecic2014}. Of 114,503 candidates, 7,903 pass a joint recall screen requiring exact greedy agreement with the reference answer in each model's assigned language. We split these facts by subject ID into map fitting, layer selection, and test partitions. The resulting sets contain 712 fitting facts, 81 validation swaps, and 1,200 test swaps. A swap pairs two distinct subjects under the same relation with different answers. Each test subject appears in only one swap. We add the direct GPT-Neo and Polyglot-Ko comparison in both directions on the archived test pairs (Appendix~\ref{app:answer_classes}).

We use the same affine fit and scoring as in Section~\ref{sec:design}. For these 32-block models we choose donor blocks from \(\{10,19\}\) and recipient blocks from \(\{10,14\}\). The pooled metric gives each swap equal weight, and the relation-macro metric gives each relation equal weight. Confidence intervals resample paired outcomes within each analysis.

\paragraph{Fixed-checkpoint language comparison.}
We keep Polyglot-Ko as the donor and Phi-2 as the English recipient. We compare English and Korean prompts for Polyglot-Ko on the 397 test swaps where it also recalls both facts in English. We refit a separate map for each language using the same 419 calibration facts that Polyglot-Ko recalls in both languages. Both conditions use the selected Korean-to-English layer pair. The resulting difference reflects the combined effect of changing the donor prompt language and fitting the corresponding map.

\subsection{Transfer results and sensitivity}

\paragraph{Changing donor language with fixed models.}
With Polyglot-Ko donating to Phi-2, English donor prompts yield 69.0\% accuracy (274/397) and Korean donor prompts yield 55.7\% (221/397). The paired difference is 13.4 points (95\% CI [9.1, 17.4]). Both conditions hold the checkpoints, patch blocks, recipient prompts, and calibration fact IDs fixed. Each uses a separately fitted map. The comparison measures sensitivity to donor prompting and its fitted map jointly.

\paragraph{Cross-language and English-only transfer.}
In the original Phi-2 comparisons, cross-language maps beat their shuffled counterparts by \MacroShuffleGain{} points with equal relation weights (95\% CI [\MacroShuffleGainLow, \MacroShuffleGainHigh]) and 41.4 points with equal swap weights (95\% CI [39.1, 43.5]). Across all four cross-language directions in Table~\ref{tab:historical}, cross-language minus English-only accuracy is \AllPairMacroGap{} points with equal relation weights and \AllPairPooledGap{} points with equal swap weights (paired 95\% intervals).

\begin{table}[H]
  \caption{Transfer accuracy (\%) on 1,200 matched swaps. Macro gives each relation equal weight for the affine map. The other accuracy columns weight swaps equally. The unpatched recipient produced the donor answer on zero swaps in every direction. Blocks are one-indexed.}
  \label{tab:historical}
  \centering
  \begin{tabular}{@{}llrrrrr@{}}
    \toprule
    Donor & Recipient & Blocks & Affine & Shuffle & Self & Macro \\
    \midrule
    \HistoricalDirectionRows
    \DirectNeoRows
    \bottomrule
  \end{tabular}
\end{table}

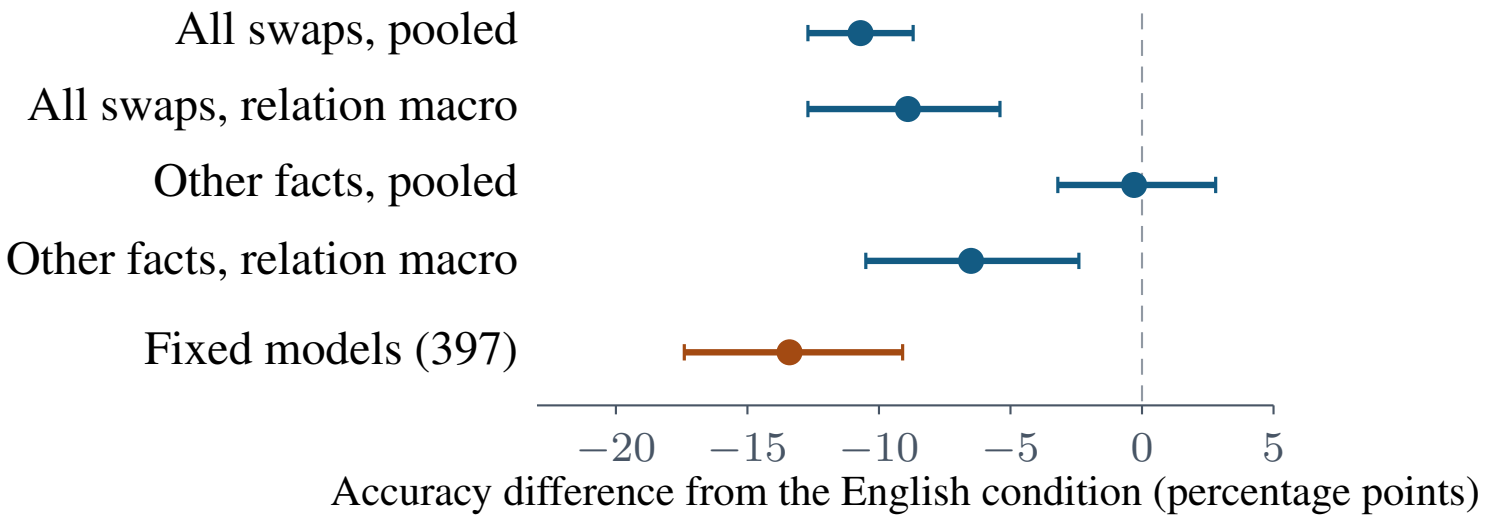
\begin{figure}[!ht]
  \centering
  \begin{tikzpicture}[x=.174cm,y=.54cm,font=\small]
    \draw[controlgray!60,densely dashed] (0,.05) -- (0,4.86);
    \draw[controlgray] (-23,0) -- (5,0);
    \foreach \tick in {-20,-15,-10,-5,0,5} {
      \draw[controlgray] (\tick,0) -- (\tick,-.11)
        node[below,font=\footnotesize] {\(\tick\)};
    }
    \foreach \yloc/\name/\lower/\upper/\estimate/\colorname in {
        4.56/{All swaps, pooled}/\AllPooledLow/\AllPooledHigh/\AllPooled/transferblue,
        3.63/{All swaps, relation macro}/\MacroGapLow/\MacroGapHigh/\MacroGap/transferblue,
        2.70/{Other facts, pooled}/\OtherPooledLow/\OtherPooledHigh/\OtherPooled/transferblue,
        1.77/{Other facts, relation macro}/\MacroOtherGapLow/\MacroOtherGapHigh/\MacroOtherGap/transferblue,
        .65/{Fixed models (397)}/\FixedKoreanDifferenceLow/\FixedKoreanDifferenceHigh/\FixedKoreanDifference/controlamber} {
      \node[anchor=east,align=right] at (-23,\yloc) {\name};
      \draw[\colorname,very thick] (\lower,\yloc) -- (\upper,\yloc);
      \draw[\colorname,semithick] (\lower,\yloc-.10) -- (\lower,\yloc+.10);
      \draw[\colorname,semithick] (\upper,\yloc-.10) -- (\upper,\yloc+.10);
      \fill[\colorname] (\estimate,\yloc) circle[radius=2.45pt];
    }
    \node[anchor=north,font=\footnotesize] at (-9,-.64)
      {Accuracy difference from the English condition (percentage points)};
  \end{tikzpicture}
  \caption{Paired accuracy differences and 95\% bootstrap intervals for the original comparisons. The first four rows compare Phi-2 cross-language transfer and English-only transfer. The last compares Korean and English donor prompts with fixed checkpoints and a separate map for each language.}
  \label{fig:gaps}
\end{figure}

\paragraph{Benchmark composition.}
In the original Phi-2 comparisons, questions about languages account for 706 of 1,200 swaps and show a pooled gap of 17.9 points. On the other 494 swaps the pooled gap is 0.3 points, despite a large directional difference (42.9\% English to Korean and 20.9\% Korean to English). The equal-relation gap on those facts is 6.5 points with or without the removal of relations with fewer than 20 swaps. Excluding the five most frequent donor answers leaves 745 swaps and an 8.3-point equal-relation gap. Figure~\ref{fig:gaps} and Table~\ref{tab:sensitivity} give the paired intervals for these retrospective checks.

\paragraph{Answer-class controls.}
On questions about a person's native language, holding out one answer class during map fitting changes accuracy by \MeanHoldoutGap{} points relative to a size-matched fit. Exact subject matching improves on within-answer shuffling by \MeanWithinAnswerGap{} points. Both contrasts average the four cross-language directions (Appendix~\ref{app:answer_classes}).

\paragraph{English recall in Polyglot-Ko.}
We reran English factual prompts for Polyglot-Ko on the historical test subjects, using the same canonical scoring rule. It recalled the donor answer on 565 of 1,200 swaps and both subjects' answers on 397. The supplement records the replay counts. These measurements describe recall on the selected panel. The model card documents a private training corpus, so these results leave its overlap with the English models' sources unmeasured \citep{eleutherpolyglotcard}.

\begin{table}[!ht]
  \centering
  \small
  \caption{Phi-2 cross-language minus English-only accuracy in percentage points with paired 95\% bootstrap intervals. Donor answer frequencies are computed over the 1,200 held-out swaps. A relation remains in a subset if it has at least one included swap unless the 20-swap filter is applied.}
  \label{tab:sensitivity}
  \begin{tabular}{@{}lrrll@{}}
    \toprule
    Subset & Swaps & Relations & Pooled & Relation macro \\
    \midrule
    \HistoricalSensitivityRows
    \bottomrule
  \end{tabular}
\end{table}

\begin{table}[H]
  \centering
  \small
  \caption{Original affine transfer accuracy (\%) by relation. EN-only averages both English checkpoint directions. Cross-language runs pair Phi-2 with Polyglot-Ko. Asterisks indicate facts about language.}
  \label{tab:relations}
  \begin{tabular}{@{}llrrrr@{}}
    \toprule
    Property & Relation & Swaps & EN-only & EN\(\to\)KO & KO\(\to\)EN \\
    \midrule
    \HistoricalRelationRows
    \bottomrule
  \end{tabular}
\end{table}

\Needspace{12\baselineskip}
\section{Direct model comparison and native-language controls}
\label{app:answer_classes}

\paragraph{Direct GPT-Neo and Polyglot-Ko.}
We reconstruct the original fitting and validation partitions from the frozen candidate file, archived recall masks, and split seed. Reapplying the pairing procedure recovers all 1,200 historical test swaps in order. We use the same 712 fitting facts and select layers on the 81 validation swaps. The final two rows of Table~\ref{tab:historical} report the direct comparison.

\paragraph{Hold out an answer class.}
We fix both models at block 10 for all answer-class controls. We evaluate the native-language relation (Wikidata P103). A class enters the holdout analysis if it has at least 20 test swaps with that donor answer and at least two fitting facts for P103. For each class we remove every fitting fact with that answer ID across all relations. For the size-matched control we remove the same number of facts per relation from other answer classes, repeating the draw three times. We score the same held-out swaps for the class in every condition. The answer class is a property of the reference answer, independent of the prompt language.

\begin{table}[H]
  \centering
  \small
  \caption{Accuracy change in points after excluding each answer class from fitting, relative to the mean of three size-matched fits that retain the class. Removed counts fitting facts. Results average across swaps within each class. KO denotes Polyglot-Ko.}
  \label{tab:answer_holdout}
  \begin{tabular}{@{}lrrrrrr@{}}
    \toprule
    Answer & Swaps & Removed & Neo\(\to\)KO & KO\(\to\)Neo & Phi\(\to\)KO & KO\(\to\)Phi \\
    \midrule
    \AnswerHoldoutRows
    \bottomrule
  \end{tabular}
\end{table}

\paragraph{Shuffle within answer classes.}
We fit on 362 P103 facts from answer classes with at least two fitting anchors. We compare exact subject matching, a permutation within each answer class, and a permutation across the entire fitting subset. Each permutation moves every donor state away from its original partner. The first shuffle preserves answer-class agreement while breaking subject correspondence. We average five permutations per shuffle condition. Table~\ref{tab:answer_shuffle} reports the 270 test swaps with a donor answer represented in that fitting subset. Across directions, within-answer shuffling improves on global shuffling by \MeanWithinGlobalGap{} points. Intervals resample swaps conditional on the fitted maps. The supplementary results include all 281 P103 swaps and per-class holdout intervals.

\begin{table}[H]
  \centering
  \small
  \caption{Native-language transfer accuracy (\%) with different fitting correspondences. The final column gives the matched minus within-answer difference in points and its paired 95\% interval.}
  \label{tab:answer_shuffle}
  \begin{tabular}{@{}lrrrl@{}}
    \toprule
    Checkpoint direction & Matched & Within answer & Global shuffle & Matched minus within \\
    \midrule
    \AnswerShuffleRows
    \bottomrule
  \end{tabular}
\end{table}

\Needspace{12\baselineskip}
\section{Matched bilingual replication details}
\label{app:replication}

\paragraph{Matched panel.}
We run all four prompt-language combinations in both directions between Kanana-2-3B-Base and Apertus-8B \citep{kanana2026,apertus2025}. From 93,301 candidates, we retain facts both models recall in both languages. We use 320 fitting facts, 63 validation swaps, and 409 test swaps over six relations, with disjoint subjects across splits. Each retained test relation has at least 20 swaps. The primary contrast is mean same-language minus mean cross-language transfer, giving each relation equal weight. We select one block pair per checkpoint direction on validation and reuse it across the four cells. Each cell receives its own alignment in the primary analysis. We then reuse maps fitted in English or Korean and fit a map pooled over both languages (Appendix~\ref{app:replication}).

\paragraph{Transfer results.}
With separately fitted maps, same-language transfer leads by 3.2 points from Kanana to Apertus and 3.8 points in reverse on the primary split. The strongest cell is cross-language in both checkpoint directions (Table~\ref{tab:replication}). For Kanana to Apertus, reusing the Korean-donor map for both donor languages changes the same-language advantage to \(-6.5\) points (95\% CI [\(-9.3\), \(-3.9\)]). The second subject split selects the same layers and reverses both point estimates. Across three splits, the estimated gaps range from \(-3.4\) to 3.2 and from \(-0.7\) to 3.8 points, respectively (Table~\ref{tab:split_stability}).

\begin{table}[H]
  \centering
  \caption{Relation-macro transfer accuracy (\%) on the same 409 swaps in every cell. The last column gives the same-language advantage in percentage points with a paired 95\% interval.}
  \label{tab:replication}
  \begin{tabular}{@{}lrrrrl@{}}
    \toprule
    Checkpoint direction & EN\(\to\)EN & EN\(\to\)KO & KO\(\to\)EN & KO\(\to\)KO & Same minus cross \\
    \midrule
    \ReplicationGridRows
    \bottomrule
  \end{tabular}
\end{table}

\paragraph{Donor subject controls.}
Replacing the full donor prompt with the subject name changes mean cross-language accuracy by 0.2 points for Kanana to Apertus (95\% CI [\(-1.9\), 2.1]) and 0.3 points in reverse (95\% CI [\(-1.1\), 1.4]). Fitting directly from input lookup embeddings yields 7.3\% in either direction, below the name-only block states. On the 401 swaps with an eligible wrong donor, patching its state raises accuracy on that donor's own answer by 16.0 and 19.3 points across the two checkpoint directions. Repeated within-relation shuffles and the equal-budget parallel-text fit show much lower transfer (Table~\ref{tab:replication_controls}).

\paragraph{Map and donor controls.}
The all-English fit uses English states on both sides in every cell. The Korean-donor fit uses the same Korean-donor map for both donor languages with recipient language fixed. The pooled fit uses all four language combinations for each fitting fact. Each within-relation shuffle permutes calibration states within a relation and drops relations with only one anchor. The matched fit uses the same calibration subset. We average three shuffles. The parallel fit uses 320 English--Korean sentence pairs drawn from OPUS Tatoeba v2023-04-12 (CC BY 2.0 FR) and fits the map on sentence-end states at the same blocks \citep{tiedemann2012,zhou2026}. All controls use the same held-out factual swaps. For name-only donors we keep the full-prompt fitted map and change the donor input to the subject name.

\begin{table}[!ht]
  \centering
  \small
  \caption{Mean cross-language transfer accuracy (\%), with equal weight by relation and between prompt-language directions. Matched anchors and shuffles use the same within-relation calibration subset.}
  \label{tab:replication_controls}
  \begin{tabular}{@{}lrrrrr@{}}
    \toprule
    Checkpoint direction & Full prompt & Name only & Matched anchors & Shuffled & Parallel text \\
    \midrule
    \ReplicationControlRows
    \bottomrule
  \end{tabular}
\end{table}

\begin{table}[!ht]
  \centering
  \small
  \caption{Same-language advantage by fitting protocol, in percentage points with paired 95\% intervals. Positive values favor the same-language cells.}
  \label{tab:replication_maps}
  \begin{tabular}{@{}lllll@{}}
    \toprule
    Checkpoint direction & Per cell & All-English fit & Korean donor fit & Pooled fit \\
    \midrule
    \ReplicationMapRows
    \bottomrule
  \end{tabular}
\end{table}

\paragraph{Changing the donor relation with the subject held fixed.}
We rerun the cross-language cells on donors that recall a second fact about the same subject. We compare full factual prompts and restrict the relation comparison to cases where the tokens through the patched subject position actually change. For English donors, the alternate relation changes transfer by \(-0.5\) points for Kanana to Apertus (151 swaps) and \(-0.3\) points in reverse (122 swaps). For Korean donors only 26 and 33 swaps have different prefixes at the patched position. The raw paired outcomes and intervals for these smaller subsets are in the supplement.

\begin{figure}[!ht]
  \centering
  \includegraphics[width=\linewidth]{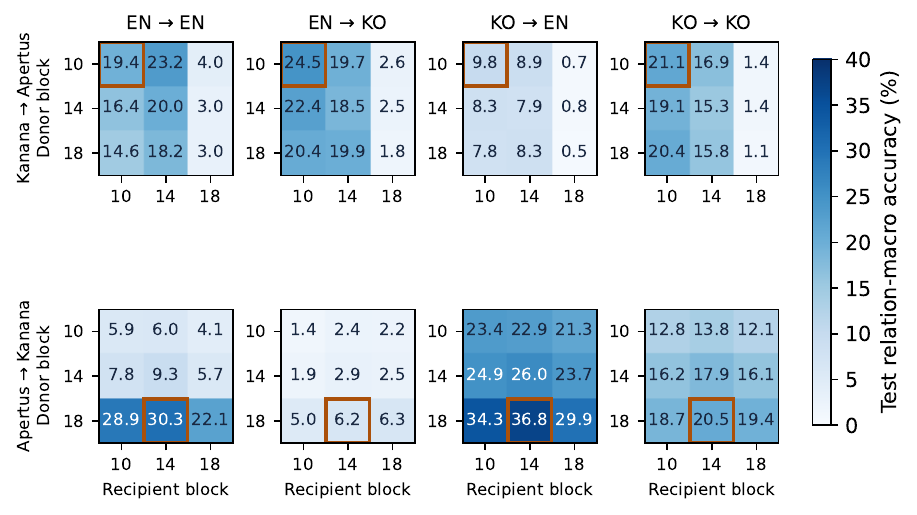}
  \caption{Layer-pair sensitivity on the 409 matched swaps. Cells give test relation-macro accuracy in percent. The outlined cell in each panel is the common block pair selected on validation within each checkpoint direction.}
  \label{fig:layers}
\end{figure}

\paragraph{Layer selection.}
The shared validation-selected pairs are blocks \(10\to10\) for Kanana to Apertus and \(18\to14\) in reverse. Separately selecting layers for each prompt-language cell changes mean transfer by \(-0.4\) and \(-0.6\) points, respectively, within the independently scored layer grid. The grid uses the same test swaps in a different batch layout. Two shared-pair cells differ from Table~\ref{tab:replication} by 0.14 points. Figure~\ref{fig:layers} gives the full layer sweep.

\begin{table}[!ht]
  \centering
  \small
  \caption{Same-language advantage across subject splits, in percentage points with paired 95\% intervals. Each seed repartitions subjects and refits the maps. Intervals are conditional on the split and the resulting alignment.}
  \label{tab:split_stability}
  \begin{tabular}{@{}lrrll@{}}
    \toprule
    Split seed & Swaps & Relations & Kanana\(\to\)Apertus & Apertus\(\to\)Kanana \\
    \midrule
    \SplitRows
    \bottomrule
  \end{tabular}
\end{table}

In the answer-disjoint panel, we reserve answer IDs jointly across fitting and validation so that held-out answers appear in neither. On 297 swaps across four relations, mean cross-language accuracy is 12.2\% and 16.0\% in the two checkpoint directions. It exceeds the shuffle control in every cross-language cell. This split uses 169 fitting facts, compared with 320 in the primary panel, and the models already recall the test facts before any intervention.

\paragraph{Prompt and scoring sensitivity.}
We rescreen both models on both subject facts under each prompt variant and compare the same swaps before and after the change. The question paraphrase retains 44 cross-language swaps in both directions. Its performance differences are unresolved. Using the English subject label in both languages retains 174 swaps and reduces Apertus-to-Kanana transfer by 11.3 points (95\% CI [\(-21.5\), \(-0.8\)]). On 144 matched swaps, scored using a listed alias at the start of a greedy continuation, the same-language advantages are 2.8 points (95\% CI [\(-1.4\), 7.1]) and 0.7 points (95\% CI [\(-3.8\), 5.0]). Cross-language patches also raise the difference between the donor and original answers' mean token log probabilities by 3.7 and 4.0 nats per token from the unpatched runs.

\section{Exploratory language coverage}
\label{app:breadth}

We also screen English, Spanish, Japanese, and Korean with Qwen3-1.7B-Base, EuroLLM-1.7B, and XGLM-1.7B. Neither Qwen3 checkpoint pair yields a jointly recalled four-language panel. We therefore evaluate matched two-language panels separately. Table~\ref{tab:breadth} reports additional prompt-language pairs for Qwen3 and EuroLLM. In the Japanese--Korean panel, both cross-language conditions beat shuffled alignment in both checkpoint directions. The 73 swaps all ask for a person's native language. These panels differ in relation composition and case selection, so they measure transfer under separate recall screens.

\begin{table}[!ht]
  \centering
  \small
  \caption{Exploratory relation-macro transfer accuracy (\%) across additional languages. The final columns follow the ordering in the Prompts column.}
  \label{tab:breadth}
  \begin{tabular}{@{}lrrlrr@{}}
    \toprule
    Prompts & Swaps & Relations & Checkpoint direction & First\(\to\)second & Second\(\to\)first \\
    \midrule
    \BreadthRows
    \bottomrule
  \end{tabular}
\end{table}

\end{document}